\documentclass[3p,twocolumn]{elsarticle}

\journal{Pattern Recognition Letters}

\usepackage{amsmath,amssymb,bm}
\usepackage{booktabs}
\usepackage{graphicx}
\usepackage{multirow}
\usepackage{url}
\usepackage[hidelinks]{hyperref}

\newcommand{\Frozen}{\textsc{Frozen}}
\newcommand{\FT}{\textsc{Fine-Tuning}}

\newcommand{\Acc}{\mathrm{Acc}}

\begin{document}

\begin{frontmatter}

\title{Crossover Diagnostics for Frozen and Fine-Tuned Transfer Recognition}

\author[inst2]{Rajdeep Naha\corref{cor1}}
\ead{f20221218@goa.bits-pilani.ac.in}
\author[inst1]{Suman Sanyal}
\ead{sanyal@gim.ac.in}
\author[inst2]{Snehanshu Saha}
\ead{snehanshus@goa.bits-pilani.ac.in}

\cortext[cor1]{Corresponding author}
\address[inst2]{BITS Goa, India}
\address[inst1]{Goa Institute of Management, India}

\begin{abstract}
Frozen-backbone linear probing and end-to-end fine-tuning are standard
adaptation endpoints for pretrained recognition models. Freezing preserves the
pretrained representation and reduces update variance, whereas fine-tuning can
reduce representation bias by moving the encoder toward the downstream task.
This letter formulates their comparison as a local bias--variance crossover and
uses the formulation to define a compact diagnostic rule for assigning transfer
regimes. The population
term is the representation-bias cost of keeping the encoder fixed, and the
finite-sample term is the update-variance cost of estimating task-driven encoder
changes. We evaluate this diagnostic view in a matched six-dataset benchmark
spanning vision, audio, and text recognition. For each dataset, label budget,
and seed, frozen and fine-tuned transfer use the same labelled subset,
train/validation split, pooled representation, and linear head family. Paired
uncertainty analysis shows that ImageNet-100 at 1\% labels is the only resolved
frozen-feature advantage, whereas most 10\% comparisons favour fine-tuning.
The rule normalizes fixed-probe task-alignment gain by paired uncertainty in
the fine-tuning--frozen gap and uses a fixed, non-tuned threshold: alignment
gain must exceed the paired uncertainty scale to indicate a resolved
fine-tuning regime. It identifies the resolved frozen case, the resolved
fine-tuning cases, and the near-crossover cases in the benchmark.
\end{abstract}


\end{frontmatter}

\begin{highlights}
\item A bias--variance crossover organizes frozen and fine-tuned transfer.
\item An alignment-to-uncertainty score assigns transfer regimes.
\item Paired gaps separate resolved wins from near-crossover cases.
\item The benchmark covers vision, audio, and text recognition.
\end{highlights}

\section{Introduction}

Pretrained encoders are routinely reused for recognition tasks in vision,
speech, and language. The downstream adaptation choice is often made between
two endpoints. In frozen-feature transfer, the pretrained encoder is held fixed
and only a classifier is trained on top. In full fine-tuning, task gradients
update both the classifier and the encoder. Freezing is stable, inexpensive,
and less exposed to noisy task-gradient updates \citep{sanyal2026pel,ye2023freeze}. Fine-tuning is more flexible,
but can distort pretrained features or overfit when labelled data are scarce
\citep{kumar2022distort,shachaf2021fine}. Linear probing is also a standard evaluation protocol
for self-supervised representations
\citep{chen2020simclr,he2020moco,grill2020byol,caron2021dino}, while
fine-tuning remains the dominant transfer mechanism
\citep{pan2010survey,zhuang2021survey,kornblith2019transfer}.

The practical question is not whether one endpoint is uniformly superior. A
pretrained encoder may already provide a useful task representation, in which
case encoder updates add variance without improving alignment. In another task,
the pretrained representation may be poorly aligned, and fine-tuning can reduce
this representation bias even at small label budgets. The relevant comparison
is therefore a crossover between the bias cost of freezing and the variance cost
of estimating an encoder update.

This letter makes three contributions. First, it states a local profiled-risk
comparison for frozen and fine-tuned transfer. Second, it converts the
comparison into a regime-assignment rule based on fixed-probe alignment gain
and paired transfer uncertainty, with a fixed threshold that is not tuned on
the benchmark. Third, it evaluates the rule and supporting diagnostics in a
matched benchmark across six recognition datasets. The results
show that representation movement alone is not decisive. Fine-tuning wins when
movement improves task alignment beyond seed-level uncertainty; freezing
remains preferable when task-driven encoder movement fails to improve fixed-
probe alignment.

\section{Crossover formulation and diagnostics}
\label{sec:crossover}

Let $f_\phi:\mathcal X\to\mathcal Z$ be a pretrained encoder and let
$g_\theta$ be a downstream classifier. Write an encoder update as
$\phi=\phi_0+\delta$, where $\phi_0$ is the pretrained checkpoint. For a fixed
recognition task, define the profiled population risk
\[
F(\delta)=\min_\theta R(\phi_0+\delta,\theta),
\]
where the downstream head has been optimized out. The frozen endpoint uses
$\delta=0$. Full fine-tuning estimates an update $\widehat\delta_n$ from $n$
labelled examples.

Assume that $F$ is locally twice differentiable around a profiled optimum
$\delta^\star$, with positive Hessian $H$, and that the fine-tuning update
satisfies
\[
\mathbb E(\widehat\delta_n-\delta^\star)=o(n^{-1/2}),
\qquad
\mathrm{Cov}(\widehat\delta_n-\delta^\star)=\Sigma/n+o(n^{-1}).
\]
A local second-order expansion gives
\begin{equation}
\mathbb E\{F(\widehat\delta_n)-F(0)\}
=
\frac{1}{2n}\operatorname{tr}(H\Sigma)
-
\{F(0)-F(\delta^\star)\}
+
o(n^{-1}).
\label{eq:crossover}
\end{equation}
A proof sketch: expand $F$ to second order at $\delta^\star$ under the stated regularity and moment conditions, take expectations, and combine with $F(\delta^\star) - F(0) = -\{F(0)-F(\delta^\star)\}$; a full derivation is available in the Supplementary Material.
The first term is the finite-sample cost of estimating an encoder update. The
second term is the population cost of leaving the pretrained representation
fixed. Freezing is favoured when the update-variance term dominates;
fine-tuning is favoured when the representation-bias cost of freezing dominates.

\subsection{Controlled Gaussian illustration}
\label{sec:gaussian_toy}

\begin{figure}[t]
    \centering
    \includegraphics[width=\linewidth]{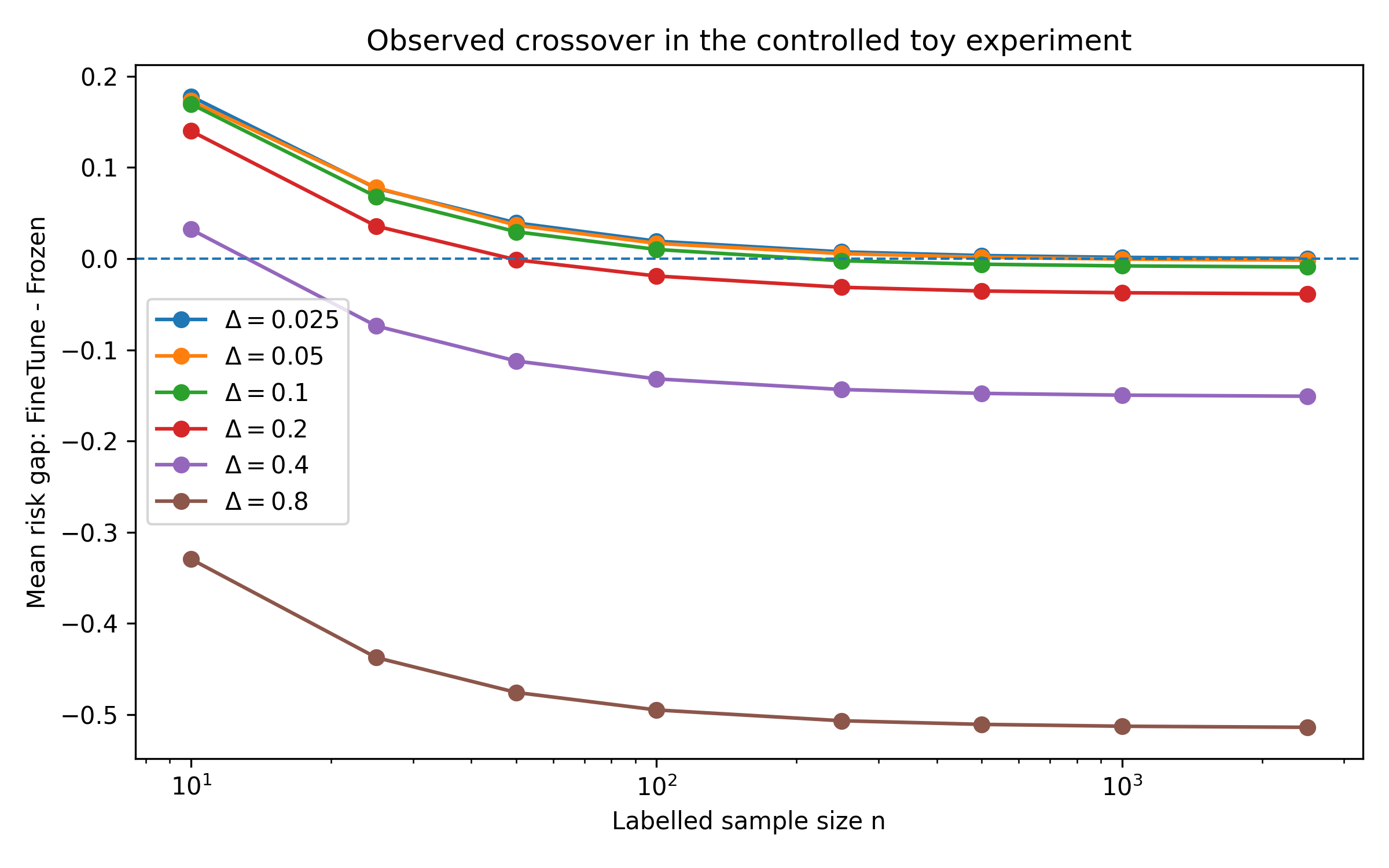}
    \caption{Controlled Gaussian illustration of the local crossover.
    Positive values favour freezing; negative values favour fine-tuning.}
    \label{fig:toy_crossover}
\end{figure}

We illustrate the comparative statics of Eq.~\eqref{eq:crossover} with a
two-dimensional Gaussian regression experiment. Let $X\sim N(0,I_2)$ and
$y=u_\star^\top X+\varepsilon$, $\varepsilon\sim N(0,\sigma^2)$, with
$u_\star=(1,0)^\top$. A one-dimensional encoder with angle $\alpha$ uses
$z_\alpha=u(\alpha)^\top X$, $u(\alpha)=(\cos\alpha,\sin\alpha)^\top$. The
frozen pretrained encoder is $z_0=u(\Delta)^\top X$, where $\Delta$ controls
the mismatch between the pretrained representation and the Bayes-optimal
direction. After profiling out the scalar downstream head,
$F(\alpha)=\sigma^2+\sin^2(\alpha)$, and the bias cost of freezing is
$B=F(\Delta)-F(0)=\sin^2(\Delta)$. Figure~\ref{fig:toy_crossover} plots the
resulting risk gap for $\sigma=1$, $\Delta\in\{0.025,0.05,0.10,0.20,0.40,0.80\}$,
and $n\in\{10,25,50,100,250,500,1000,2500\}$, with 5000 Monte Carlo
repetitions per setting. Larger mismatch $\Delta$ moves the crossover to
smaller $n$, confirming the sign rule in Eq.~\eqref{eq:crossover}.

The population quantities in Eq.~\eqref{eq:crossover} are not observed directly
in deep-transfer experiments. We therefore use diagnostics aligned with the two
terms. For dataset $D$, label fraction $f$, and seed $s$, the paired transfer
accuracy gap is
\[
\Delta_{D,f,s}
=
\Acc^{\FT}_{D,f,s}-\Acc^{\Frozen}_{D,f,s}.
\]
Negative values favour frozen transfer and positive values favour fine-tuning.
Early encoder-update instability is measured by
\[
GV_{D,f,s}
=
\frac{1}{d(K-1)}
\sum_{t=1}^{K}\|g_{D,f,s,t}-\bar g_{D,f,s}\|_2^2,
\]
where $g_{D,f,s,t}$ is the flattened gradient on a fixed encoder subset during
the first $K$ fine-tuning steps. Feature drift is
\[
FD_{D,f,s}
=
1-\frac{1}{N}\sum_i
\frac{\langle z_i^{(0)},z_i^{(\mathrm{ft})}\rangle}
{\|z_i^{(0)}\|_2\|z_i^{(\mathrm{ft})}\|_2}.
\]
Task-alignment gain is measured by fitting the same offline linear probe to
pretrained and fine-tuned features:
\[
A_{D,f}=P^{(\mathrm{ft})}_{D,f}-P^{(0)}_{D,f}.
\]
To convert these diagnostics into a compact regime assignment, let
$h_{D,f}$ denote the half-width of the paired 95\% confidence interval for the
fine-tuning--frozen test-accuracy gap, expressed on the same accuracy scale as
$A_{D,f}$. We define the alignment-to-uncertainty score
\begin{equation}
\widehat\Gamma_{D,f}
=
\frac{A_{D,f}}{h_{D,f}+\varepsilon},
\label{eq:gamma_rule}
\end{equation}
Here $\varepsilon = 10^{-8}$ is used only for numerical stabilization and does not affect the sign or scale of $\hat{\Gamma}$ in any reported case.
The threshold is fixed by the units of the score rather than tuned on the benchmark: $\widehat\Gamma_{D,f}=1$
means that the alignment gain equals the paired uncertainty scale. The
corresponding diagnostic rule is
\begin{equation}
\begin{aligned}
\widehat\Gamma_{D,f} &< 0 \;\Rightarrow\; \text{frozen side}, \\
0 \le \widehat\Gamma_{D,f} &< 1 \;\Rightarrow\; \text{near crossover}, \\
\widehat\Gamma_{D,f} &\ge 1 \;\Rightarrow\; \text{fine-tuning side}.
\end{aligned}
\label{eq:diagnostic_rule}
\end{equation}
The rule compares the alignment gain produced by fine-tuning with the
seed-level uncertainty in the paired transfer comparison. Negative alignment
gain assigns the case to the frozen side. Positive alignment gain that remains
below paired uncertainty is treated as a near-crossover case rather than a
resolved fine-tuning regime. A fine-tuning-side assignment requires alignment
gain larger than the paired uncertainty scale.

\section{Experimental protocol}
\label{sec:protocol}

The benchmark uses six downstream recognition datasets: ImageNet-100 \citep{deng2009imagenet} and
CIFAR-100 \citep{krizhevsky2009learning} for vision, SpeechCommands \citep{warden2018speech} and FSDKaggle2018 \citep{fonseca2018general, fonseca2019fsdkaggle2018} for audio, and AG News
and DBpedia for text \citep{zhang2015character}. The pretrained encoders are a ResNet-18 for vision, an
M11 one-dimensional convolutional network for audio, following self-supervised speech representation approaches such as wav2vec 2.0 \citep{baevski2020wav2vec2}, and a four-layer
Transformer encoder for text. The encoders are pretrained with SimCLR-style
contrastive learning using modality-specific augmentations \citep{chen2020simclr}.

For each dataset, label fraction $f\in\{1\%,10\%,100\%\}$, and seed, the
labelled subset is sampled from the official training split and divided into
train and validation subsets using a fixed stratified rule. The official test
split is held out until final evaluation. Frozen and fine-tuned transfer use
the same labelled subset, train/validation split, pooled representation, and
linear head family. The frozen--fine-tuned comparison is therefore paired by
seed. The paired 95\% confidence interval half-width $h_{D,f}$ is computed as a t-interval over five paired seed-level accuracy differences ($t_{0.975,\,df=4} \times$ standard error of the mean paired difference). The random-initialisation baseline is used only to check that pretraining
is beneficial under the protocol.

\section{Results}
\label{sec:results}

\subsection{Paired transfer gaps}

Table~\ref{tab:paired} reports paired fine-tuning minus frozen-transfer gaps
for the two low label budgets. At 1\% labels, ImageNet-100 is the only resolved
frozen-feature advantage. AG News and DBpedia show resolved fine-tuning
advantages. CIFAR-100, SpeechCommands, and FSDKaggle2018 are near-crossover
cases because their confidence intervals overlap zero. At 10\% labels, the
comparison shifts toward fine-tuning for five of the six datasets.

\begin{table}[t]
\centering
\caption{Paired fine-tuning minus frozen-transfer accuracy gaps. Negative gaps
favour frozen transfer.}
\label{tab:paired}
\resizebox{\linewidth}{!}{%
\begin{tabular}{llcccc}
\toprule
Modality & Dataset & Budget & Mean gap & 95\% CI half-width & Interpretation \\
\midrule
Vision & ImageNet-100    & 1\%  & -2.10 & 1.65 & resolved frozen advantage \\
Vision & CIFAR-100       & 1\%  &  3.31 & 6.10 & near crossover \\
Audio  & SpeechCommands  & 1\%  &  0.68 & 7.48 & near crossover \\
Audio  & FSDKaggle2018   & 1\%  &  0.82 & 1.88 & near crossover \\
Text   & AG News         & 1\%  &  2.27 & 2.11 & resolved fine-tuning advantage \\
Text   & DBpedia         & 1\%  & 23.84 & 0.47 & resolved fine-tuning advantage \\
\midrule
Vision & ImageNet-100    & 10\% &  4.47 & 0.66 & resolved fine-tuning advantage \\
Vision & CIFAR-100       & 10\% & 12.35 & 0.60 & resolved fine-tuning advantage \\
Audio  & SpeechCommands  & 10\% &  6.97 & 1.13 & resolved fine-tuning advantage \\
Audio  & FSDKaggle2018   & 10\% &  2.34 & 4.54 & near crossover \\
Text   & AG News         & 10\% &  2.32 & 0.14 & resolved fine-tuning advantage \\
Text   & DBpedia         & 10\% & 18.36 & 0.12 & resolved fine-tuning advantage \\
\bottomrule
\end{tabular}}
\end{table}

The paired analysis rules out a simple label-budget rule. The same 1\% label
fraction produces a resolved frozen win on ImageNet-100, resolved fine-tuning
wins on AG News and DBpedia, and near-crossover behaviour on CIFAR-100 and the
audio datasets.

\subsection{Diagnostic evidence}

Table~\ref{tab:diagnostics} reports the diagnostic quantities. The Observed regime column restates the paired-uncertainty classification from Table 1, for comparison against the $\hat{\Gamma}$-based Diagnostic regime reported separately in Table 3. The alignment
gain column is the difference between the offline probe accuracy on fine-tuned
features and the offline probe accuracy on pretrained features. The sign and
magnitude of this gain track the paired transfer gap more directly than feature
drift alone. We additionally report the mean silhouette coefficient of class clusters in representation space,
$$s = \frac{1}{n}\sum_{i=1}^{n} \frac{b_i - a_i}{\max(a_i, b_i)},$$
where $a_i$ is the mean intra-class distance and $b_i$ is the mean distance to the nearest other class, computed separately for pretrained and fine-tuned features.
Table~\ref{tab:silhouette} reports the resulting scores.

\begin{table}[t]
\centering
\caption{Representation-space silhouette scores, pretrained vs.\ fine-tuned features.}
\label{tab:silhouette}
\resizebox{\linewidth}{!}{%
\begin{tabular}{llccc}
\toprule
Dataset & Budget & Silhouette (pretrained) & Silhouette (fine-tuned) \\
\midrule
ImageNet-100   & 1\%  & -0.0640 & -0.0450 \\
ImageNet-100   & 10\% & -0.0640 &  0.0020 \\
CIFAR-100      & 1\%  & -0.0862 & -0.0808 \\
CIFAR-100      & 10\% & -0.0862 & -0.0439 \\
SpeechCommands & 1\%  & -0.1069 & -0.1039 \\
SpeechCommands & 10\% & -0.1069 & -0.0792 \\
FSDKaggle2018  & 1\%  & -0.3785 & -0.3840 \\
FSDKaggle2018  & 10\% & -0.3785 & -0.4048 \\
AG News        & 1\%  &  0.0900 &  0.2819 \\
AG News        & 10\% &  0.0900 &  0.2851 \\
DBpedia        & 1\%  & -0.0287 &  0.3990 \\
DBpedia        & 10\% & -0.0287 &  0.5503 \\
\bottomrule
\end{tabular}}
\end{table}

\begin{figure}[t]
    \centering
    \includegraphics[width=0.92\linewidth]{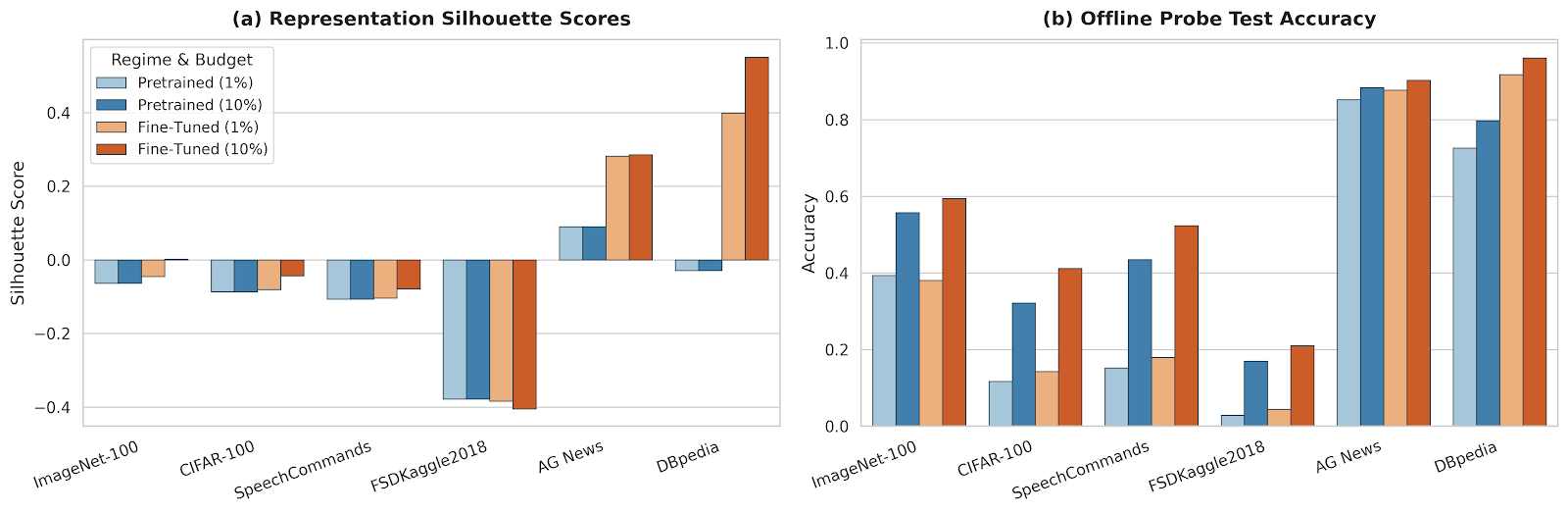}
    \caption{Representation-space diagnostics across datasets and label
    budgets. The panels compare pretrained and fine-tuned representations using
    class-separation diagnostics and offline fixed-probe task-alignment
    performance.}
    \label{fig:representation_diagnostics}
\end{figure}

\begin{figure}[t]
    \centering
    \includegraphics[width=0.92\linewidth]{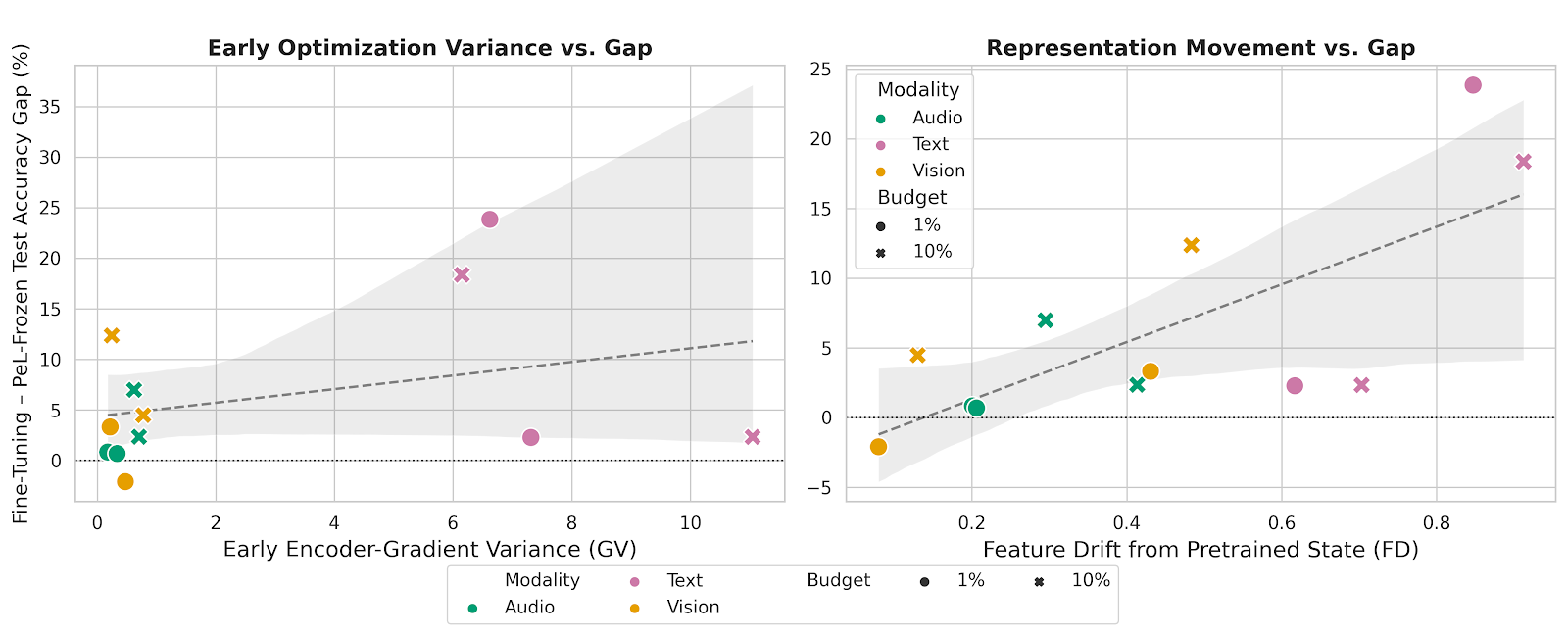}
    \caption{Theory-bridge diagnostics for frozen and fine-tuned transfer. The
    figure relates the fine-tuning--frozen accuracy gap to early encoder-gradient
    variance and feature drift across datasets and label budgets.}
    \label{fig:bridge_gv_fd}
\end{figure}

Figure~\ref{fig:representation_diagnostics} shows the
representation-space diagnostics that define the fixed-probe alignment gain,
while Figure~\ref{fig:bridge_gv_fd} relates update instability and feature
movement to the fine-tuning--frozen gap.

\begin{table}[t]
\centering
\caption{Low-label diagnostics. $A$ is offline task-alignment gain; $GV$ is
early encoder-gradient variance; $FD$ is feature drift.}
\label{tab:diagnostics}
\resizebox{\linewidth}{!}{%
\begin{tabular}{llcccc}
\toprule
Dataset & Budget & $A$ & $GV$ & $FD$ & Observed regime \\
\midrule
ImageNet-100   & 1\%  & -0.0123 & 0.4755 & 0.0795 & frozen \\
ImageNet-100   & 10\% &  0.0365 & 0.7774 & 0.1301 & fine-tuning \\
CIFAR-100      & 1\%  &  0.0260 & 0.2182 & 0.4308 & near crossover \\
CIFAR-100      & 10\% &  0.0905 & 0.2456 & 0.4835 & fine-tuning \\
SpeechCommands & 1\%  &  0.0283 & 0.3360 & 0.2060 & near crossover \\
SpeechCommands & 10\% &  0.0881 & 0.6234 & 0.2951 & fine-tuning \\
FSDKaggle2018  & 1\%  &  0.0152 & 0.1777 & 0.2007 & near crossover \\
FSDKaggle2018  & 10\% &  0.0401 & 0.7064 & 0.4135 & near crossover \\
AG News        & 1\%  &  0.0254 & 7.3140 & 0.6171 & fine-tuning \\
AG News        & 10\% &  0.0189 & 11.0523 & 0.7034 & fine-tuning \\
DBpedia        & 1\%  &  0.1914 & 6.6210 & 0.8473 & fine-tuning \\
DBpedia        & 10\% &  0.1639 & 6.1489 & 0.9125 & fine-tuning \\
\bottomrule
\end{tabular}}
\end{table}

ImageNet-100 at 1\% labels is the clearest frozen regime. Fine-tuning changes
the representation only modestly, and the offline probe on fine-tuned features
is slightly worse than the probe on pretrained features. This matches the
negative paired test gap. DBpedia shows the opposite behaviour: feature drift is
large, but the drift is accompanied by a large alignment gain, and fine-tuning
strongly outperforms frozen transfer. CIFAR-100 and SpeechCommands at 1\%
labels show positive alignment gain but unresolved paired gaps, placing them
near the crossover.

These results support the diagnostic reading of Eq.~\eqref{eq:crossover}.
Representation movement is useful when it improves task alignment. Across all twelve dataset–budget pairs, feature drift correlates with the fine-tuning–frozen accuracy gap more strongly ($r \approx 0.70$) than early encoder-gradient variance does ($r \approx 0.31$), consistent with the visual pattern in Figure 2. Freezing is
favoured when encoder updates fail to produce such alignment gain.

\subsection{Diagnostic regime assignment}

Table~\ref{tab:rule} applies Eq.~\eqref{eq:gamma_rule} to the low-label
comparisons. The score assigns ImageNet-100 at 1\% labels to the frozen side,
AG News and DBpedia to the fine-tuning side, and the unresolved audio and
CIFAR-100 low-label cases to the near-crossover region. At 10\% labels, the
same rule moves ImageNet-100, CIFAR-100, SpeechCommands, AG News, and DBpedia
to the fine-tuning side, while FSDKaggle2018 remains near the crossover.

\begin{table}[t]
\centering
\caption{Diagnostic regime assignment using the alignment-to-uncertainty score
$\widehat\Gamma=A/h$. The confidence half-width $h$ is expressed on the same
accuracy scale as $A$.}
\label{tab:rule}
\resizebox{\linewidth}{!}{%
\begin{tabular}{llcccc}
\toprule
Dataset & Budget & $A$ & $h$ & $\widehat\Gamma$ & Diagnostic regime \\
\midrule
ImageNet-100   & 1\%  & -0.0123 & 0.0165 & -0.75 & frozen side \\
ImageNet-100   & 10\% &  0.0365 & 0.0066 &  5.53 & fine-tuning side \\
CIFAR-100      & 1\%  &  0.0260 & 0.0610 &  0.43 & near crossover \\
CIFAR-100      & 10\% &  0.0905 & 0.0060 & 15.08 & fine-tuning side \\
SpeechCommands & 1\%  &  0.0283 & 0.0748 &  0.38 & near crossover \\
SpeechCommands & 10\% &  0.0881 & 0.0113 &  7.80 & fine-tuning side \\
FSDKaggle2018  & 1\%  &  0.0152 & 0.0188 &  0.81 & near crossover \\
FSDKaggle2018  & 10\% &  0.0401 & 0.0454 &  0.88 & near crossover \\
AG News        & 1\%  &  0.0254 & 0.0211 &  1.20 & fine-tuning side \\
AG News        & 10\% &  0.0189 & 0.0014 & 13.50 & fine-tuning side \\
DBpedia        & 1\%  &  0.1914 & 0.0047 & 40.72 & fine-tuning side \\
DBpedia        & 10\% &  0.1639 & 0.0012 & 136.58 & fine-tuning side \\
\bottomrule
\end{tabular}}
\end{table}

The rule makes the diagnostic claim explicit. A positive alignment gain alone
does not imply a resolved fine-tuning regime. The gain must exceed the paired
uncertainty scale. This separates the small positive gains of CIFAR-100,
SpeechCommands, and FSDKaggle2018 at 1\% labels from the resolved fine-tuning
cases in text recognition and the higher-label vision and audio cases.

The threshold is not fitted to the benchmark. It is the natural unit threshold
for the ratio in Eq.~\eqref{eq:gamma_rule}: an alignment gain equal to one
confidence half-width is the smallest gain treated as resolved. With this fixed
threshold, the diagnostic assignment agrees with the paired three-way regime
classification for all twelve 1\% and 10\% comparisons in
Table~\ref{tab:paired}. The agreement should be interpreted as internal
validation of the endpoint diagnostic rather than as evidence for intermediate
adaptation mechanisms.

\subsection{Mean-best adaptation overview}

Table~\ref{tab:meanbest} summarizes the mean-best pretrained adaptation regime
across all label budgets. Table 4 reports the regime with the higher mean accuracy at each budget, independent of paired-uncertainty resolution; several entries therefore differ from the resolved/near-crossover calls in Tables 1 and 3 — for example, CIFAR-100, SpeechCommands, and FSDKaggle2018 at 1\% labels are listed as Fine-Tuning here by mean accuracy alone, despite being near-crossover cases under paired uncertainty. Full fine-tuning dominates once the labelled fraction
reaches 10\% for all datasets in mean accuracy, although FSDKaggle2018 remains
unresolved in the paired low-budget uncertainty analysis.

\begin{table}[t]
\centering
\caption{Mean-best pretrained adaptation regime by dataset and label budget.}
\label{tab:meanbest}
\resizebox{\linewidth}{!}{%
\begin{tabular}{llccc}
\toprule
Modality & Dataset & 1\% & 10\% & 100\% \\
\midrule
Vision & ImageNet-100   & \Frozen & \FT & \FT \\
Vision & CIFAR-100      & \FT & \FT & \FT \\
Audio  & SpeechCommands & \FT & \FT & \FT \\
Audio  & FSDKaggle2018  & \FT & \FT & \FT \\
Text   & AG News        & \FT & \FT & \FT \\
Text   & DBpedia        & \FT & \FT & \FT \\
\bottomrule
\end{tabular}}
\end{table}

\section{Implications for adaptation mechanisms}
\label{sec:implications}

The crossover formulation also explains the role of intermediate adaptation
methods. Adapters, low-rank updates, and partial-layer fine-tuning lie between
the frozen and full-plasticity endpoints \citep{houlsby2019adapters, hu2021lora}, consistent with broader arguments for modular, partially-updated learning systems \citep{lecun2022path}. In Eq.~\eqref{eq:crossover}, such
methods can improve transfer when they reduce update variance without retaining
excessive representation bias. The endpoint comparison studied here identifies
the regimes that intermediate methods are expected to interpolate between. It
does not claim to rank adapters, low-rank updates, or partial fine-tuning. That
requires separate experiments in which the same diagnostic is evaluated across
restricted update subspaces.

\section{Conclusion}
\label{sec:conclusion}

This letter presented a crossover-diagnostic view of frozen and fine-tuned
transfer recognition. A local profiled-risk expansion separates the
representation-bias cost of freezing from the update-variance cost of estimating
encoder changes. In a matched six-dataset benchmark, the only resolved
frozen-feature advantage occurs for ImageNet-100 at 1\% labels. Most 10\%
comparisons favour fine-tuning. An alignment-to-uncertainty score assigns these
regimes directly: negative alignment gain identifies the frozen side, alignment
gain below paired uncertainty identifies near-crossover cases, and alignment
gain exceeding paired uncertainty identifies the fine-tuning side. The rule has
no fitted threshold beyond this uncertainty-scale normalization. Freezing is
therefore a specific crossover regime rather than a generic low-label default.

\section*{CRediT authorship contribution statement}
\textbf{Snehanshu Saha:} Supervision, Project administration.
\textbf{Suman Sanyal:} Conceptualization, Theory formulation.
\textbf{Rajdeep Naha:} Methodology, Software, Investigation, Formal analysis, Writing -- original draft.

\section*{Funding}
This work received no external funding.

\section*{Code availability}
The code supporting this study is publicly available at
\url{https://github.com/Rajdeep-naha/PEL}.

\section*{Declaration of competing interest}
The authors declare that they have no known competing financial interests or personal relationships that could have appeared to influence the work reported in this paper.

\section*{Declaration of generative AI and AI-assisted technologies in the writing process}
During the preparation of this manuscript, the authors used AI-assisted
tools, including an AI coding agent, for LaTeX formatting, compilation
troubleshooting, and manuscript structuring. All content was reviewed
and edited by the authors, who take full responsibility for the content
of the submitted manuscript.

\end{document}


\begin{frontmatter}
\title{Supplementary Material: Crossover Diagnostics for Frozen and Fine-Tuned Transfer Recognition}

\author[inst2]{Rajdeep Naha\corref{cor1}}
\ead{f20221218@goa.bits-pilani.ac.in}
\author[inst1]{Suman Sanyal}
\ead{sanyal@gim.ac.in}
\author[inst2]{Snehanshu Saha}
\ead{snehanshus@goa.bits-pilani.ac.in}

\cortext[cor1]{Corresponding author}
\address[inst2]{BITS Goa, India}
\address[inst1]{Goa Institute of Management, India}
\end{frontmatter}

\section{Proof of Theorem 1}
\label{app:proof}

\begin{assumption}[Fine-tuning estimator, full regularity]
\label{ass:regularity_full}
Let $f_\phi:\mathcal X\to\mathcal Z$ be a pretrained encoder and let $g_\theta$ be a downstream classifier. Write an encoder update as $\phi=\phi_0+\delta$, where $\phi_0$ is the pretrained checkpoint. Define the profiled downstream population risk $F(\delta)=\min_\theta R(\phi_0+\delta,\theta)$. There is a neighbourhood $U$ of a local minimiser $\delta^\star$ on which $F$ is three-times differentiable with positive-definite Hessian $H$ and a cubic remainder bound:
\[
|r(\delta)| \le C\|\delta-\delta^\star\|^3 \quad \text{for all } \delta \in U.
\]
For each $n$, let $\widehat\delta_n$ be the encoder update obtained from fine-tuning on $n$ labelled examples and let $e_n := \widehat\delta_n - \delta^\star$. For all sufficiently large $n$:
\begin{enumerate}[(i)]
    \item $\widehat\delta_n \in U$ almost surely;
    \item $\mathbb{E}[e_n] = o(n^{-1/2})$;
    \item $\|\operatorname{Cov}(e_n) - \Sigma/n\|_F = o(n^{-1})$;
    \item $\mathbb{E}\|e_n\|^3 = o(n^{-1})$.
\end{enumerate}
\end{assumption}

\begin{theorem}
\label{thm:crossover}
Under Assumption~\ref{ass:regularity_full}, with representation-bias cost $B := F(0) - F(\delta^\star)$ and variance constant $V := \frac{1}{2}\operatorname{tr}(H\Sigma)$,
\begin{equation}
\mathbb{E}\big[F(\widehat\delta_n) - F(0)\big] = \frac{V}{n} - B + o(n^{-1}).
\label{eq:supp_crossover}
\end{equation}
When $B > 0$, the leading-order sign is governed by the crossover sample size $n^\star := V/B$: freezing is favoured for $n \ll n^\star$ and fine-tuning for $n \gg n^\star$.
\end{theorem}

\begin{proof}
Since $\delta^\star$ is a local minimiser of $F$, $\nabla F(\delta^\star) = 0$. By Taylor's theorem with the cubic remainder bound on $U$, for any $\delta \in U$,
\[
F(\delta) = F(\delta^\star) + \tfrac{1}{2}(\delta - \delta^\star)^\top H (\delta - \delta^\star) + r(\delta),
\qquad |r(\delta)| \le C\|\delta - \delta^\star\|^3.
\]
Substituting $\delta = \widehat\delta_n$ and taking expectations,
\[
\mathbb{E}[F(\widehat\delta_n) - F(\delta^\star)]
= \tfrac{1}{2}\,\mathbb{E}[e_n^\top H e_n] + \mathbb{E}[r(\widehat\delta_n)].
\]
Let $m_n := \mathbb{E}[e_n]$. Then $\mathbb{E}[e_n e_n^\top] = \operatorname{Cov}(e_n) + m_n m_n^\top$, which gives
\[
\mathbb{E}[e_n^\top H e_n] = \operatorname{tr}(H\operatorname{Cov}(e_n)) + m_n^\top H m_n
= \frac{\operatorname{tr}(H\Sigma)}{n} + o(n^{-1}),
\]
using the covariance rate $\|\operatorname{Cov}(e_n) - \Sigma/n\|_F = o(n^{-1})$ and mean rate $m_n = o(n^{-1/2})$, since $m_n^\top H m_n \le \|H\|_2 \|m_n\|_2^2 = o(n^{-1})$.

The remainder satisfies $\mathbb{E}[r(\widehat\delta_n)] = o(n^{-1})$ by condition (iv) ($\mathbb{E}\|e_n\|^3 = o(n^{-1})$) and $|r(\delta)| \le C\|\delta - \delta^\star\|^3$. Therefore,
\[
\mathbb{E}[F(\widehat\delta_n) - F(\delta^\star)] = \frac{\operatorname{tr}(H\Sigma)}{2n} + o(n^{-1}) = \frac{V}{n} + o(n^{-1}).
\]
Adding $F(\delta^\star) - F(0) = -B$ to both sides yields
\[
\mathbb{E}[F(\widehat\delta_n) - F(0)] = \frac{V}{n} - B + o(n^{-1}),
\]
which proves Eq.~\eqref{eq:supp_crossover}. The crossover sample size $n^\star = V/B$ follows immediately from the leading-order sign of $V/n - B$.
\end{proof}

\begin{corollary}[Exact crossover under an exact local-quadratic regime]
\label{cor:exact}
If, in addition, $\widehat\delta_n \in U$ almost surely for every $n$ under consideration, $F$ is exactly quadratic on $U$, $\mathbb{E}[e_n] = 0$ exactly, and $\operatorname{Cov}(e_n) = \Sigma/n$ exactly, then
\[
\mathbb{E}[F(\widehat\delta_n) - F(0)] = \frac{V}{n} - B
\]
holds with equality for every such $n$, and the sign of this quantity matches $\operatorname{sign}(V/n - B)$ exactly rather than only asymptotically.
\end{corollary}